\documentclass[10pt]{article}
\usepackage[preprint]{tmlr}

\usepackage{hyperref}
\usepackage{url}
\usepackage{booktabs}
\usepackage{array}
\usepackage{amsmath}
\usepackage{amssymb}
\usepackage{xcolor}
\usepackage{graphicx}

\title{Quantum vs.\ Pseudo-Random Number Generation in Randomized Machine
 Learning Algorithms: A Controlled Empirical Study}

\author{\name Ravindranath Sedidi \email rsedidi1@umbc.edu \\
      \addr University of Maryland, Baltimore County
      \AND
      \name Charles Nicholas \email nicholas@umbc.edu \\
      \addr University of Maryland, Baltimore County
      \AND
      \name Ajinkya Borle \email aborle1@umbc.edu \\
      \addr University of Maryland, Baltimore County}

\def\month{MM}
\def\year{YYYY}
\def\openreview{\url{https://openreview.net/forum?id=XXXX}}

\begin{document}

\maketitle

% -----------------------------------------------------------------------
\begin{abstract}
Quantum random number generators (QRNGs) have been proposed as a source of superior randomness for a variety of applications, originally targeted at cybersecurity. Whether that promise extends to machine learning is less clear, and rigorous controlled comparisons against modern pseudo-random number generators (PRNGs) remain sparse. We present a fixed-input controlled study comparing two QRNG sources (the QCi photonic cloud API and the ANU quantum random number service) against two PRNG algorithms (PCG64 and MT19937) across three randomized ML algorithms: Randomized Singular Value Decomposition (SVD), K-Means clustering, and Random Forest classification. Experiments used $n=80$ trials per condition, with all five primary conditions additionally replicated at $n=121$; the SVD 16-bit condition has about 80\% statistical power for effect size $d=0.36$ at $n=121$. Of the 22 comparisons, 21 were non-significant by Welch's $t$-test at the 0.05 level, and the one exception does not survive multiple-comparison correction (Section~\ref{sec:findings}). No comparison met the strict $\pm0.20$ TOST equivalence criterion, so the study fails to reject the null hypothesis of no difference but does not establish equivalence. JZS Bayes factors~\citep{rouder2009} gave $\text{BF}_{01}$ from 0.99 to 7.10 across the 22 comparisons: 19 indicate moderate evidence for the null, two only anecdotal evidence for the null, and one (ANU SVD 32-bit at $n=80$, $\text{BF}_{01}=0.99$) is indecisive (nominally anecdotal for the alternative). For the workloads and scales tested, we find no statistically significant difference between QRNG and PRNG sources that is robust across tests, sources, or sample sizes, although a small difference for the ANU 32-bit source cannot be ruled out. API-based QRNG access also adds substantial overhead in these settings, which reflects the delivery mechanism and not the quality of the underlying devices.
\end{abstract}

% -----------------------------------------------------------------------
\section{Introduction}
\label{sec:intro}

\subsection{Motivation and Research Gap}
\label{sec:motivation}

Randomized algorithms are foundational to modern machine learning.
Randomized SVD~\citep{halko2011} accelerates large-scale dimensionality
reduction by replacing deterministic factorizations with random
projections; K-Means++ initialization seeds centroid placement from
random draws (the experiments in this paper use raw initialization, not K-Means++, so that the randomness source
acts directly at the initialization step; see Section~\ref{sec:algorithms})~\citep{arthur2007}; Random Forest achieves robustness
through stochastic feature and bootstrap sampling at every tree node. In
each case, an external randomness source, invariably a PRNG in
practice, introduces the variability the algorithm requires. The
statistical adequacy of PRNG output is assumed rather than tested.

The commercial availability of cloud QRNGs, including devices from
Quantum Computing Inc.\ (QCi) and free public endpoints such as the
Australian National University (ANU) QRNG, has prompted the question of
whether this assumption is too generous. Vendors and a growing popular
discourse suggest that ``true'' randomness derived from photonic quantum
measurement may improve the stability of randomized algorithms relative to
deterministic generators. Whether this concern has any empirical support
for mainstream ML algorithms is the question this study addresses.

Prior work is limited in three ways. First, most controlled
QRNG-vs.-PRNG comparisons have focused on Monte Carlo sampling~\citep{ghersi2017} and neural network weight initialization~\citep{bird2020,heese2024} rather than on randomized matrix algorithms or
centroid-based clustering. Second, sample sizes in prior work are
generally insufficient to distinguish a true null result from an
underpowered one: at $n < 30$ per condition, statistical power to detect
small effects ($d < 0.3$) is about 20\% or less, and the absence of
significance is interpretable only as ``inconclusive.'' Third, prior
comparisons have rarely applied formal equivalence testing: without a
procedure such as TOST~\citep{lakens2017} that positively tests for
equivalence within a practical margin, a non-significant result cannot be
cited as evidence that two sources are equivalent. This study addresses
all three gaps through algorithmic breadth, prospective power analysis,
and explicit TOST reporting.

\subsection{Contributions}
\label{sec:contributions}

\begin{enumerate}

\item \textbf{Three structurally different randomized algorithm families.}
We test Randomized SVD (a single random projection matrix drawn once per
trial), K-Means (random centroid indices drawn once at initialization),
and Random Forest (a single integer seed consumed by a scikit-learn
ensemble that internally expands it into bootstrap samples and per-split
feature subsets). The three differ in how a randomness source is
consumed: one-shot projection, initialization-only indices, and
ensemble-from-a-single-seed. This is a contrast in consumption pattern,
not a controlled contrast of injection depth.

\item \textbf{Two PRNG baselines: PCG64 and MT19937.} PCG64 (NumPy's
\texttt{default\_rng}) is the modern default for scientific computing.
MT19937~\citep{matsumoto1998}, the classical Mersenne Twister, is the de
facto standard in prior QRNG comparison work and serves as a
compatibility reference. PCG64 is a secondary check on the QCi SVD comparisons at $n=121$ only.

\item \textbf{Two QRNG sources: QCi Shannon Entropy Cloud API and ANU quantum random number service.} Using two independent quantum sources lets us check whether a result is specific to one vendor's hardware or
post-processing.

\item \textbf{Formal TOST equivalence testing and Bayesian analysis as
complementary evidence frameworks.} We report 90\% confidence intervals
for Cohen's $d$ with TOST equivalence testing (Two One-Sided Tests, a
procedure that positively establishes whether an effect is small enough
to be practically negligible; see Section~\ref{sec:stats}) at margin
$\Delta = \pm0.20$, and
complement this with Jeffreys--Zellner--Siow Bayes factors~\citep{rouder2009}
quantifying the relative evidence for the null versus alternative
hypotheses. TOST is reported as a methodological safeguard against
overinterpreting non-significance; Bayes factors provide a direct quantification of the evidence for each hypothesis.

\item \textbf{Prospective power analysis at $n=121$.} A pilot study
estimated $d=0.36$; $n=121$ provides about 80\% power at that effect size.
Observed QCi effects at $n=121$ remained within $|d| \leq 0.155$ at this improved
precision, consistent with no detectable effect, though formal equivalence
was not established.

\end{enumerate}

% -----------------------------------------------------------------------
\section{Related Work}
\label{sec:related}

\citet{halko2011} provide the theoretical foundation for Randomized SVD:
the two-stage randomized range-finder procedure yields near-optimal
low-rank approximations when projection matrices are drawn from Gaussian
distributions. Their probabilistic error bounds hold under ideal Gaussian
inputs; the framework does not characterize how the finite-period
structure of a PRNG propagates to approximation error. This gap
motivates empirical comparison with a quantum source.

\citet{bird2020} compared PRNG and QRNG sources for neural network weight
initialization, reporting accuracy gains of $0.1$--$2.82$ percentage
points under QRNG initialization across several classification benchmarks.
The reported differences were not accompanied by formal significance
tests, and per-condition sample sizes were generally below $n=20$,
providing insufficient power to distinguish sampling noise from a
systematic effect. Our work applies rigorous statistical methodology to
the same class of question across three algorithms, with sample sizes
designed by a priori power analysis.

\citet{ghersi2017} evaluated four pseudo-random generators, including the
Mersenne Twister, against a QRNG for molecular Monte Carlo simulations.
Their central finding was that the Mersenne Twister was statistically
indistinguishable from the QRNG, whereas lower-quality generators with
known structural defects showed measurable differences. We extend this
result to randomized matrix algorithms and clustering, where the
randomness--algorithm interaction is structurally different from Monte
Carlo integration.

\citet{heese2024} tested biased and unbiased QRNG sources against a
standard PRNG baseline in neural network weight initialization using real
quantum hardware, finding no statistically significant difference. Their
use of physical hardware rules out network latency or API buffering as
confounds. Our study is consistent with this null result across a broader set
of algorithms and extends it to a cloud-API QRNG deployment, which is the
practically relevant delivery channel for most ML practitioners.

Taken together, the literature provides a partial picture: the null
result appears for Monte Carlo sampling (when high-quality PRNGs are used)
and neural network initialization, but has not been examined for
randomized matrix algorithms or centroid-based clustering with adequate
statistical power.

% -----------------------------------------------------------------------
\section{Methodology}
\label{sec:method}

\subsection{Randomness Sources}
\label{sec:sources}

\textbf{MT19937} (Mersenne Twister) serves as the primary PRNG baseline
for SVD experiments, accessed via
\texttt{make\_prng\_source(seed, 'mt19937')}
(\texttt{Generator(MT19937(seed))}), and as the internal random state
for scikit-learn's \texttt{RandomState}, used by both \texttt{KMeans}
and \texttt{RandomForestClassifier} when an integer
\texttt{random\_state} seed is passed. For SVD, the
\texttt{standard\_normal} method of the seeded generator produces the
projection matrix directly. MT19937 has period $2^{19937}-1$ and
623-dimensional equidistribution at 32-bit precision~\citep{matsumoto1998}.
It is also the de facto standard PRNG in prior QRNG comparison
work, making it the appropriate reference point against that literature.

\textbf{PCG64} (Permuted Congruential Generator, 64-bit output) serves as
a secondary PRNG baseline. It is included because it backs NumPy's
\texttt{default\_rng(seed)} and has been the NumPy default since
version~1.17 (2019), making it the generator most practitioners use
without explicitly choosing it. PCG64 passes the TestU01 BigCrush battery and has a 64-bit output word and 128-bit state; the 16-bit and 32-bit
experimental conditions refer exclusively to the integer output width of
the QRNG sources under comparison, not to either PRNG baseline. Its role in this study is a secondary check on the QCi SVD comparisons at $n=121$ only.

Both PRNGs are widely used and have been tested extensively with the batteries commonly used to assess statistical randomness quality: PCG64 passes TestU01 BigCrush, and in the published TestU01 results MT19937 fails only the linear-complexity tests of BigCrush, a known consequence of its linear recurrence. Neither is certified against NIST SP~800-90B, which addresses
cryptographic entropy-source validation rather than the statistical
quality relevant to randomized algorithms.

\textbf{QCi Shannon Entropy Cloud API} provides unsigned 16-bit integers
derived from photonic quantum measurements, accessed via authenticated
POST requests to the QCi production endpoint. Raw \texttt{uint16}
integers are transformed to Gaussian floats through a two-step pipeline:
(1)~uniform normalization $(x + 0.5) / 65536.0$ mapping integers to the
open interval $(0,1)$; (2)~inverse normal CDF via
\texttt{scipy.stats.norm.ppf()} mapping uniform$(0,1)$ values to
$\mathcal{N}(0,1)$. \texttt{scipy.stats.norm.ppf} uses default
parameters ($\mu=0,\,\sigma=1$). For 32-bit mode, consecutive
\texttt{uint16} pairs are concatenated as
$(x_{\mathrm{high}} \ll 16) \mid x_{\mathrm{low}}$ to form
\texttt{uint32} values before uniform normalization by $2^{32}$.

\textbf{ANU QRNG} provides unsigned 16-bit integers from a photonic
vacuum fluctuation source, accessed via two tiers of the same underlying
service. The free public endpoint (\texttt{qrng.anu.edu.au}, no
authentication required) imposes a limit of one request per minute with a
maximum of 1024 integers per request; the $n=80$ 16-bit ANU K-Means and RF runs used this
tier (one request per K-Means trial, 62~s apart, and one request for all 80 RF seeds, July 2026), and every other ANU run, including every 32-bit run and the $n=121$ K-Means and RF runs, used the paid API described next; in all ANU K-Means and RF runs, direct quantum integers are used exactly as for QCi (as centroid indices via $\text{idx} = x \bmod n_{\text{samples}}$ for K-Means, and as the \texttt{random\_state} seed for RF). For the
SVD experiment, direct use requires 250{,}000 integers per trial; at the
free tier's 1 request/minute limit this is infeasible ($\approx$245
requests $\times$ 62~s $\approx$ 4.2 hours per trial). We instead use the
paid ANU Quantum Numbers API (\texttt{api.quantumnumbers.anu.edu.au}, AWS
Marketplace, authenticated via API key, \$0.005 per request), whose
higher throughput makes fetching the required integers directly per trial
practical across all $n=121$ and all $n=80$ trials. The ANU SVD experiment is run
at both output precisions: 16-bit (250{,}000 \texttt{uint16} per trial;
29{,}645 requests in total at $n=121$) and 32-bit (500{,}000 \texttt{uint16} per trial,
concatenated into 250{,}000 \texttt{uint32} as described for QCi above;
59{,}169 requests in total at $n=121$). In every ANU SVD trial, each value of the projection matrix is computed directly from these fetched quantum integers (one \texttt{uint16} per value at 16-bit, one concatenated \texttt{uint32} per value at 32-bit). SVD therefore uses the same
direct-quantum-integer methodology as K-Means and RF throughout, at both
bit-widths.

\textbf{ANU SVD at $n=80$.} The 80 trials at each bit width were collected in requests of up to 1{,}024 \texttt{uint16} values (245 planned requests per 16-bit trial and 489 per 32-bit trial) and are compared against the same $n=80$ MT19937 baseline as the QCi SVD rows. The service occasionally returned short or empty responses (0.70\% of requests at 16-bit and 1.03\% at 32-bit), sometimes in bursts. Every value used was written to an append-only archive with a SHA-256 checksum per request before use; responses lost in one early crash, before responses were archived on arrival, were never used, and the affected trial was completed with new requests. After five short or empty responses within 10~s, collection paused for 90~s (in the earliest runs it stopped and was resumed later), and each trial was completed with additional requests until it held exactly its planned number of values. Across both bit widths the archives hold 59{,}209 requests and 60{,}000{,}000 values with no checksum failures, and the Frobenius error of each of the 160 trials was recomputed from the archived raw values and matched the reported value to six decimals. A data-quality screen of the archived values (715 tests, Bonferroni threshold $0.05/715$) found that 0 of 715 tests fail at the corrected threshold. Two per-trial effects that the tests can resolve exceed their practical thresholds while passing the corrected threshold (51 others, all in tests on small subsets of the responses, exceed them only where the test is too small to resolve that size), the lag-1 correlation of the raw values in 16-bit trial 56 ($r=-0.0055$, threshold 0.005) and the mean of the raw values in 32-bit trial 8 ($+0.0054$ SD, threshold 0.005), each the extreme among the 80 trials of its bit width; both trials remain in every analysis. No trial was excluded from any analysis. Sensitivity analyses for the ANU SVD 32-bit comparison are in Appendix~\ref{app:anu_svd_n80}.

\subsection{Experimental Algorithms}
\label{sec:algorithms}

\textbf{Randomized SVD.} Randomness enters at a single well-defined
injection point: the projection matrix $\mathbf{\Omega}$, drawn once per
trial from the randomness source. The algorithm computes
\begin{equation}
 \mathbf{Y} = \mathbf{A}\,\mathbf{\Omega},
 \qquad \mathbf{\Omega} \in \mathbb{R}^{5000 \times 50},
 \label{eq:svd-proj}
\end{equation}
extracts an orthonormal basis $\mathbf{Q}$ via QR decomposition, forms
$\mathbf{B} = \mathbf{Q}^{\!\top}\mathbf{A}$, computes the exact SVD of
the smaller matrix $\mathbf{B}$, and reconstructs the low-rank
approximation. The metric is the Frobenius reconstruction error
$\|\mathbf{A} - \mathbf{U\Sigma V}^{\!\top}\|_F$. The ground-truth
matrix $\mathbf{A}$ is a fixed $5{,}000\times 5{,}000$ matrix loaded from
disk (generated once via \texttt{default\_rng(42).random}), ensuring
$\mathbf{A}$ is never regenerated at experiment time. The target
approximation rank is $k=50$; this refers to the rank of the low-rank
approximation being computed, not to the rank of $\mathbf{A}$ itself,
which is full rank.

\textbf{K-Means Clustering.} Randomness enters at centroid
initialization: $k=10$ initial centroids are selected directly from the
dataset (raw initialization, not K-Means++, so that the randomness source
acts directly at the initialization step). The QRNG arm selects them via
$\text{idx} = x \bmod n_{\text{samples}}$, where $x$ is a \texttt{uint16}
value at 16-bit and a concatenated \texttt{uint32} value at 32-bit. In the
PRNG arm the integer seed is passed to scikit-learn with
\texttt{init='random'}, which draws the $k$ initial centroids from the
dataset without replacement using that seed.
The dataset is a synthetic \texttt{make\_blobs} dataset with
$n_{\text{samples}}=3{,}000$, $n_{\text{features}}=50$, $k=10$ centers,
\texttt{cluster\_std}$=2.0$, \texttt{random\_state}$=42$.
\texttt{cluster\_std}$=2.0$ produces moderate cluster overlap, yielding
meaningful inertia variance across initializations. The metric is final
inertia after convergence (\texttt{n\_init=1}, max.\ 300 iterations).

\textbf{Random Forest.} Randomness operates at loop level throughout
training: every tree draws a bootstrap sample from the training set and
selects a random feature subset at every split node. The aggregate effect
is captured in the out-of-bag (OOB) error rate. For each trial, a single
integer from the randomness source is used as the \texttt{random\_state}
seed for \texttt{RandomForestClassifier(n\_estimators=100,
oob\_score=True, max\_features='sqrt')}. The dataset uses
\texttt{cluster\_std}$=10.0$ to ensure sufficient OOB error variance
($\bar{x}\approx 8.8\%$, $\text{SD}\approx 0.004$) for detecting
differences between sources. Calibration testing showed that
\texttt{cluster\_std} below 9.0 produces near-zero OOB error with no
inter-trial variance (ceiling effect); 10.0 was selected as the minimum
value yielding error rates in the 5--20\% range.

Unlike SVD, where QRNG integers are transformed into a
high-dimensional floating-point structure (a $5{,}000\times50$ projection
matrix), and K-Means, where they index existing data points, the RF experiment uses a single integer
as a \texttt{random\_state} seed. When an integer seed is passed to
scikit-learn, it is used to construct a \texttt{numpy.random.RandomState}
instance~\citep{sklearn_check_random_state}, which follows NumPy's legacy
MT19937 seeding path~\citep{numpy_legacy_random}. For an integer seed in
$[0, 2^{32}-1]$, that path expands the seed into MT19937's 624-word state
with the single-integer initializer of the reference implementation
(\texttt{init\_genrand}). The reference authors introduced this
initializer in 2002 to correct an earlier scheme in which the most
significant bit of the seed was not well reflected in the state, and they
recommend it in place of the earlier routines, directing users who need
seeds longer than 32 bits to the array-based
\texttt{init\_by\_array}~\citep{matsumoto2002}. The seed therefore serves
only to select a starting state: the forest draws per-tree integer seeds
from the resulting MT19937 stream, and each tree's bootstrap sample and
split-level randomness are generated inside scikit-learn from its
per-tree seed. A 16-bit and a 32-bit seed differ only in the set of
starting states from which the trials are sampled. We therefore do not
expect seed width to affect the results, and Random Forest is reported at
16-bit only for the primary comparisons.

As an empirical check, we additionally ran the ANU RF condition with
32-bit seeds ($n=80$; each seed formed from two concatenated
\texttt{uint16} draws as described in Section~\ref{sec:sources}). All 80
seeds exceeded $65{,}535$ (range $180{,}018{,}345$ to
$4{,}229{,}279{,}774$), so none could have been produced at 16-bit width.
The 32-bit condition did not differ significantly from the MT19937 baseline (OOB error
$0.08801$ vs.\ $0.08768$; $d=-0.081$, $p=0.611$, $\text{BF}_{01}=5.20$)
or from the 16-bit ANU condition ($0.08801$ vs.\ $0.08780$; $d=-0.051$, 16-bit minus 32-bit, $p=0.748$, $\text{BF}_{01}=5.59$). At $n=80$ this rules out large but not
small seed-width effects (90\% CI for $d$ between the two ANU conditions:
$-0.312$ to $+0.211$). This supplementary check is not counted among the
comparisons in Tables~\ref{tab:main} and~\ref{tab:bayes}.

\subsection{Statistical Framework}
\label{sec:stats}

\textbf{Welch's $t$-test} compares the means of the PRNG and QRNG error
distributions. Welch's variant is used in preference to Student's
$t$-test because it does not assume equal variances between the two
groups. Since one of the questions under study is whether QRNG and PRNG
sources differ in variability, assuming equal variance would build the
answer into the test. Welch's test remains valid when variances are
equal, so it is the safer default here at negligible cost in power. A
significant difference would indicate a systematic bias
in one source's ability to produce outputs that minimize reconstruction
error or inertia. In the five QCi comparisons at $n=80$, this test returned
$p > 0.50$.

\textbf{Cohen's $d$} quantifies effect size using pooled standard
deviation:
\begin{equation}
 d = \frac{\bar{x}_{\text{PRNG}} - \bar{x}_{\text{QRNG}}}
 {s_{\text{pooled}}}.
 \label{eq:cohens-d}
\end{equation}
We use the conventional thresholds from~\citet{cohen1988}: negligible for
$|d| < 0.20$, small for $0.20 \leq |d| < 0.50$.

\textbf{TOST equivalence testing}~\citep{lakens2017} moves beyond
failure-to-reject by positively establishing that effects are too small to
be practically meaningful. The equivalence margin is
\begin{equation}
 \Delta = 0.20
 \label{eq:tost-margin}
\end{equation}
(Cohen's convention for the boundary between negligible and small
effects). TOST equivalence is established when the 90\% CI for $d$ falls
entirely within $(-0.20,+0.20)$.

\textbf{Power analysis.} A pilot study estimated $d=0.36$. Using a
two-tailed test at $\alpha=0.05$ and 80\% power, this prescribes
approximately $n=121$ trials per condition (normal approximation;
$n=121$ gives about 80\% power, 79.6\% by the exact noncentral-$t$
calculation; the $n=121$ conditions share the $n=80$ PRNG seeds
43--122 and use separately drawn QRNG samples; see
Section~\ref{sec:power} for independence considerations). The pilot-specified $n$ was achieved for the five QCi
conditions and for the ANU SVD 16-bit, SVD 32-bit, K-Means 16-bit,
K-Means 32-bit and RF 16-bit conditions; the $n=80$ QCi trial sets and
the $n=80$ ANU SVD, K-Means and RF conditions have 80\% power for
$d\approx 0.45$. All MT19937 SVD baselines use \texttt{make\_prng\_source(seed, 'mt19937')}, and the PCG64 baseline uses the same seeds, with PRNG seeds drawn from the contiguous range $43$--$163$ (the $n=121$ set) to ensure
reproducibility; the $n=80$ SVD conditions use seeds $43$--$122$, a true
subset of this range. Seeds were selected as a contiguous range for
reproducibility; no systematic interaction between seed value and
algorithm output was observed.

% -----------------------------------------------------------------------
\section{Results}
\label{sec:results}

\subsection{Main Results}
\label{sec:main-results}

Table~\ref{tab:main} reports the primary comparison results: the five
QCi conditions at $n=80$ and their $n=121$ replications, together with
the ANU comparisons for each algorithm. Table~\ref{tab:prng_comparison} reports the PRNG algorithm comparison
for SVD.

\begin{table}[t]
\caption{Primary comparison results ($n=80$ per condition unless noted).
 Cohen's $d$ defined per Equation~\eqref{eq:cohens-d}; sign convention:
 negative $d$ indicates QRNG mean exceeds PRNG mean.
 TOST equivalence criterion: 90\% CI $\subseteq (-0.20,+0.20)$;
 not achieved at current sample sizes.
 The QRNG source and the sample size are given in each block header; the $n=121$ conditions reuse
 the $n=80$ PRNG baseline trials (seeds 43--122) and add seeds 123--163,
 while their QRNG samples are separate draws; because the baseline is
 shared, they are not statistically independent of the $n=80$ conditions
 (see Section~\ref{sec:power}).
 PRNG baseline is MT19937 for every row in this table, with no exceptions
 at either bit-width (16, 32), either QRNG source (QCi, ANU), or either
 sample size ($n=80$, $n=121$): SVD rows via
 \texttt{make\_prng\_source(seed, 'mt19937')} (\texttt{Generator(MT19937(seed))}),
 K-Means and RF rows via scikit-learn's \texttt{RandomState} (also MT19937),
 accessed through integer \texttt{random\_state}.
 The bit-width condition (16-bit, 32-bit) refers to the integer output
 precision of the QRNG source only; MT19937 has a 32-bit output word and is unaffected by this variable.}
\label{tab:main}
\begin{center}
\resizebox{\textwidth}{!}{%
\begin{tabular}{@{}lrllrrrrrl@{}}
\toprule
Experiment & $n$ & Mean (PRNG) & Mean (QRNG) & SD (PRNG) & SD (QRNG)
 & $p$-value & $d$ & TOST & 90\% CI for $d$ \\
\midrule
\multicolumn{10}{l}{\textit{QCi QRNG, $n=80$}} \\
SVD 16-bit & 80 & 1443.642 & 1443.630 & 2.789 & 2.650 & 0.978 & $+$0.004 & No & ($-$0.257,\;$+$0.266) \\
SVD 32-bit & 80 & 1443.642 & 1443.737 & 2.789 & 3.272 & 0.843 & $-$0.031 & No & ($-$0.293,\;$+$0.230) \\
K-Means 16-bit & 80 & 1{,}220{,}391 & 1{,}257{,}499 & 332{,}441 & 392{,}183 & 0.520 & $-$0.102 & No & ($-$0.364,\;$+$0.160) \\
K-Means 32-bit & 80 & 1{,}220{,}391 & 1{,}215{,}721 & 332{,}441 & 358{,}337 & 0.932 & $+$0.014 & No & ($-$0.248,\;$+$0.275) \\
RF 16-bit & 80 & 0.08768 & 0.08799 & 0.0042 & 0.0041 & 0.635 & $-$0.075 & No & ($-$0.337,\;$+$0.187) \\
\midrule
\multicolumn{10}{l}{\textit{ANU QRNG, $n=80$}} \\
SVD 16-bit & 80 & 1443.642 & 1443.571 & 2.789 & 3.020 & 0.878 & $+$0.024 & No & ($-$0.237,\;$+$0.286) \\
SVD 32-bit & 80 & 1443.642 & 1442.832 & 2.789 & 2.399 & 0.051 & $+$0.311 & No & ($+$0.048,\;$+$0.575) \\
K-Means 16-bit & 80 & 1{,}220{,}391 & 1{,}236{,}841 & 332{,}441 & 361{,}488 & 0.765 & $-$0.047 & No & ($-$0.309,\;$+$0.214) \\
K-Means 32-bit & 80 & 1{,}220{,}391 & 1{,}241{,}299 & 332{,}441 & 373{,}056 & 0.709 & $-$0.059 & No & ($-$0.321,\;$+$0.202) \\
RF 16-bit & 80 & 0.08768 & 0.08780 & 0.0042 & 0.0043 & 0.856 & $-$0.029 & No & ($-$0.290,\;$+$0.233) \\
\midrule
\multicolumn{10}{l}{\textit{QCi QRNG, $n=121$}} \\
SVD 16-bit & 121 & 1443.501 & 1443.275 & 2.728 & 3.027 & 0.542 & $+$0.079 & No & ($-$0.134,\;$+$0.291) \\
SVD 32-bit & 121 & 1443.501 & 1443.482 & 2.728 & 2.830 & 0.957 & $+$0.007 & No & ($-$0.205,\;$+$0.219) \\
K-Means 16-bit & 121 & 1{,}257{,}254 & 1{,}246{,}726 & 370{,}093 & 393{,}407 & 0.830 & $+$0.028 & No & ($-$0.185,\;$+$0.240) \\
K-Means 32-bit & 121 & 1{,}257{,}254 & 1{,}302{,}833 & 370{,}093 & 332{,}090 & 0.314 & $-$0.130 & No & ($-$0.342,\;$+$0.083) \\
RF 16-bit & 121 & 0.08749 & 0.08812 & 0.0041 & 0.0039 & 0.230 & $-$0.155 & No & ($-$0.367,\;$+$0.058) \\
\midrule
\multicolumn{10}{l}{\textit{ANU QRNG, $n=121$}} \\[2pt]
SVD 16-bit & 121 & 1443.501 & 1443.484 & 2.728 & 2.797 & 0.961 & $+$0.006 & No & ($-$0.206,\;$+$0.219) \\
SVD 32-bit & 121 & 1443.501 & 1443.369 & 2.728 & 3.264 & 0.733 & $+$0.044 & No & ($-$0.168,\;$+$0.256) \\
K-Means 16-bit & 121 & 1{,}257{,}254 & 1{,}262{,}020 & 370{,}093 & 398{,}635 & 0.923 & $-$0.012 & No & ($-$0.225,\;$+$0.200) \\
K-Means 32-bit & 121 & 1{,}257{,}254 & 1{,}165{,}028 & 370{,}093 & 357{,}226 & 0.050 & $+$0.254 & No & ($+$0.040,\;$+$0.467) \\
RF 16-bit & 121 & 0.08749 & 0.08828 & 0.0041 & 0.0046 & 0.162 & $-$0.180 & No & ($-$0.393,\;$+$0.032) \\
\bottomrule
\end{tabular}}
\end{center}
\end{table}

\begin{table}[t]
\centering
\caption{PRNG algorithm comparison for SVD, $n=121$ for all rows (seeds
43--163). PCG64 and MT19937 are each compared against the same QCi QRNG
samples at both bit-widths. MT19937 has a 32-bit output word, but in this pipeline both MT19937 and PCG64 generate each Gaussian value from 64 bits of generator output, so neither baseline is precision-matched to the 16-bit or 32-bit QRNG integers.}
\label{tab:prng_comparison}
\vspace{4pt}
\begin{tabular}{lcccc}
\toprule
PRNG condition & $n$ & $p$-value & $d$ & 90\% CI for $d$ \\
\midrule
PCG64 vs.\ QCi QRNG (16-bit) & 121 & 0.304 & $+0.132$ & $(-0.080, +0.345)$ \\
PCG64 vs.\ QCi QRNG (32-bit) & 121 & 0.636 & $+0.061$ & $(-0.151, +0.273)$ \\
MT19937 vs.\ QCi QRNG (16-bit) & 121 & 0.542 & $+0.079$ & $(-0.134, +0.291)$ \\
MT19937 vs.\ QCi QRNG (32-bit) & 121 & 0.957 & $+0.007$ & $(-0.205, +0.219)$ \\
\bottomrule
\end{tabular}
\par\smallskip
{\footnotesize\raggedright Source files: PCG64 baseline (both PCG64 rows),
\texttt{svd\_\allowbreak anu\_\allowbreak direct\_\allowbreak bits16\_\allowbreak n121\_\allowbreak 20260817.csv}
(\texttt{prng\_error} column); QCi 16-bit samples and MT19937 baseline
(both 16-bit rows),
\texttt{svd\_\allowbreak n5000\_\allowbreak bits16\_\allowbreak 20260626\_\allowbreak 090733.csv};
QCi 32-bit samples and MT19937 baseline (both 32-bit rows),
\texttt{svd\_\allowbreak n5000\_\allowbreak bits32\_\allowbreak 20260701\_\allowbreak 094356.csv}.\par}
\end{table}

\subsection{Key Findings}
\label{sec:findings}

\textbf{No statistically significant difference was detected in the five
QCi comparisons at $n=80$ or the PCG64 comparisons.} Every Welch's $t$-test across
these five comparisons returned $p > 0.50$ (Table~\ref{tab:main}), and
the two additional PCG64 comparisons at $n=121$ (16-bit: $p=0.304$; 32-bit:
$p=0.636$; Table~\ref{tab:prng_comparison}) similarly failed to reach
significance. Within these seven comparisons, the absence of a significant difference holds
across algorithms that consume a randomness source in structurally
different ways: SVD transforms a large block of random values into a
single projection matrix once per trial; K-Means draws a handful of
integer indices at initialization; RF passes a single integer seed to a
scikit-learn ensemble that expands it internally. The pattern does not extend
to every condition: the two mean comparisons at or near the 0.05 line, both from the
ANU 32-bit source, are discussed below.

The contrast between PCG64 and MT19937 against the same QCi QRNG samples
warrants comment. At 16-bit, PCG64 yields $d = +0.132$ and MT19937
$d = +0.079$, a difference of 0.053; at 32-bit, PCG64 yields $d = +0.061$
and MT19937 $d = +0.007$, a difference of 0.054
(Table~\ref{tab:prng_comparison}). At $n = 121$, the standard error of
Cohen's $d$ is approximately $1/\sqrt{n/2} \approx 0.13$, so a difference
of roughly 0.05 between the two generators' estimates is well under half a
standard error and is consistent with generator-specific sampling noise
rather than a systematic interaction between any particular PRNG output
distribution and the QCi transformation pipeline. The two generators also
agree in sign at both bit-widths, which makes this interpretation better
supported than it would be for a same-magnitude, opposite-sign contrast.

\textbf{In eleven of the fifteen QCi and ANU comparisons, the QRNG arm had a
higher standard deviation than the MT19937 baseline; one of these variance
differences reached nominal significance.} (Standard deviations are
reported in Table~\ref{tab:main}.) For QCi, SD(QRNG) exceeded SD(PRNG)
for SVD 32-bit, K-Means 16-bit and K-Means 32-bit and was lower for SVD
16-bit and RF 16-bit (three of five); for ANU, SD(QRNG) was higher in
eight of ten comparisons (SVD 16-bit, K-Means 16-bit, K-Means 32-bit and RF 16-bit
at $n=80$; SVD 16-bit, SVD 32-bit, K-Means 16-bit and RF 16-bit at
$n=121$) and lower for SVD 32-bit at $n=80$ and K-Means 32-bit at $n=121$. This variability
comparison is distinct from the sign of Cohen's $d$, which reflects the
direction of the \emph{mean} difference: a negative $d$ indicates a higher
QRNG mean error. For QCi, the two agree for SVD 32-bit ($d=-0.031$) and
K-Means 16-bit ($d=-0.102$), with higher QRNG variability and higher QRNG
mean error, and for SVD 16-bit ($d=+0.004$), lower on both; they diverge
for RF 16-bit ($d=-0.075$ with \emph{lower} QRNG variability) and K-Means
32-bit ($d=+0.014$ with \emph{higher} QRNG variability). For ANU, they
agree for K-Means 16-bit ($d=-0.047$), K-Means 32-bit ($d=-0.059$) and RF
16-bit ($d=-0.029$) at $n=80$ and for K-Means 16-bit ($d=-0.012$) and RF
16-bit ($d=-0.180$) at $n=121$, with higher QRNG variability and higher
QRNG mean error, and for SVD 32-bit at $n=80$ ($d=+0.311$) and K-Means
32-bit at $n=121$ ($d=+0.254$), lower on
both; they diverge for SVD 16-bit at $n=80$ ($d=+0.024$) and at $n=121$
($d=+0.006$) and SVD 32-bit at $n=121$
($d=+0.044$), where QRNG variability was higher but the QRNG mean error
was lower. Apart from ANU K-Means 32-bit at $n=121$ and ANU SVD 32-bit at
$n=80$ (discussed below),
all mean effects are negligible. A Levene's test (median-centered) for
equality of variances was non-significant for fourteen of the fifteen
comparisons (minimum $p = 0.106$ among those fourteen, for ANU SVD 32-bit
at $n=80$);
the exception is ANU SVD 32-bit at $n=121$ ($p=0.021$, variance ratio
1.43), which does not remain significant after a Bonferroni correction for
the fifteen tests (adjusted $p=0.32$). The five QCi replications at
$n=121$ likewise show no significant variance difference (minimum
$p=0.23$). This pattern is descriptive: the fifteen comparisons share
baselines and are not independent, and the QRNG and PRNG arms differ in how
raw output is transformed (Section~\ref{sec:sources}; see also the transform confound paragraph in Section~\ref{sec:limitations}), so the pattern
should not be attributed to the entropy source alone.

\textbf{Change in $d$ from 16-bit to 32-bit QRNG output.} Moving from 16-bit to 32-bit QRNG output changed $d$ (computed from unrounded $d$) by $-0.036$ for QCi SVD ($+0.004$ to $-0.031$, $n=80$) (the $n=121$ replication, whose baseline contains those $n=80$ baseline trials but whose QRNG sample is a separate draw, gives a change of $-0.072$, from $+0.079$ to $+0.007$, without a sign change), by $+0.116$ for QCi K-Means ($-0.102$ to $+0.014$, $n=80$), by $+0.038$ for ANU SVD ($+0.006$ to $+0.044$, $n=121$), by $+0.287$ for ANU SVD ($+0.024$ to $+0.311$, $n=80$), by $-0.012$ for ANU K-Means ($-0.047$ to $-0.059$, $n=80$) and by $+0.266$ for ANU K-Means ($-0.012$ to $+0.254$, $n=121$, QRNG draws separate from the $n=80$ pair). Bootstrap SEs are 0.12 to 0.17 (5{,}000 joint resamples of the shared baseline and both QRNG samples, close to the analytic $\sqrt{2/n}$). Of these seven changes, two exceed one SE: ANU K-Means at $n=121$ (2.07 SE, bootstrap SE 0.128) and ANU SVD at $n=80$ (1.75 SE, bootstrap SE 0.164); the other five are 0.07 to 0.69 SE. The 32-bit comparisons of those two pairs have $p=0.0497$ (ANU K-Means, $n=121$) and $p=0.0507$ (ANU SVD, $n=80$); no comparison in the other five pairs approaches significance (Table~\ref{tab:main}). The sign of $d$ changed for QCi SVD and QCi K-Means (both $n=80$) and for ANU K-Means at $n=121$, and did not change for ANU SVD (at $n=121$ and at $n=80$) or ANU K-Means at $n=80$. The four estimates in the two QCi pairs that changed sign lie close to zero, so small changes can move them across zero, and these QCi sign changes are unremarkable. The 32-bit sides of the two ANU pairs that exceed one SE are the flagged results disclosed below, and neither survives multiple-comparison correction; the two pairs therefore restate those flagged results rather than providing independent evidence of a precision effect. For Random Forest, seed width is examined separately by the ANU RF 32-bit versus 16-bit check in Section~\ref{sec:algorithms}.

\textbf{One comparison reached nominal significance.} ANU K-Means 32-bit
at $n=121$ yielded $p=0.0497$ (0.050 in Table~\ref{tab:main}) and
$d=+0.254$, with ANU giving lower mean inertia than MT19937; this is the
only mean difference in the study below 0.05. It is not supported by three
alternative checks: Fisher's exact test on the proportion of trials
reaching the best K-Means solution (17 of 121 for ANU versus 9 of 121 for
MT19937) gives $p=0.145$, a Mann--Whitney test gives $p=0.061$, and the
Bayes factor is uninformative ($\text{BF}_{01}=1.14$ at $r=0.707$; 0.90
under the narrow prior only, leaning slightly toward the alternative). It
does not remain significant after a Bonferroni correction for the 22
comparisons in Table~\ref{tab:bayes} (adjusted $p=1.00$; the ANU SVD 32-bit
comparison at $n=80$ also has adjusted $p=1.00$). It also runs
opposite to QCi K-Means 32-bit at $n=121$ ($d=-0.130$) and to ANU K-Means
32-bit at $n=80$ ($d=-0.059$).

Three results for the ANU 32-bit source are nominally significant or borderline: the K-Means comparison at $n=121$ ($p=0.0497$), the SVD comparison
at $n=80$ ($p=0.0507$, $d=+0.311$, $\text{BF}_{01}=0.99$), and the Levene
test for SVD at $n=121$ ($p=0.021$). None survives Bonferroni correction
(adjusted $p=1.00$ for the first two and $0.32$ for the Levene test). In
the SVD comparison at $n=80$ the ANU error is lower than the MT19937
baseline, and the Bayes factor is close to 1 at the default prior (0.80 at
the narrow prior, 1.28 at the wide prior), so we regard this comparison as
inconclusive and not as support for either hypothesis. We did not exclude
any trial, and all 80 trials at both bit widths enter every analysis. We
cannot rule out a small difference for the ANU 32-bit source. Sensitivity analyses for the SVD comparison are in Appendix~\ref{app:anu_svd_n80}.

MT19937 is the primary PRNG baseline for SVD; it has a 32-bit output word, but NumPy draws 64 bits per Gaussian value from it, as from PCG64. Compared
directly against QCi 32-bit at $n=121$, MT19937 yields $d=+0.007$
($p=0.957$, $\text{BF}_{01}=7.10$; Tables~\ref{tab:prng_comparison}
and~\ref{tab:bayes}), a non-significant and negligible difference with
moderate Bayesian evidence for the null. PCG64, the secondary PRNG baseline in this study, has a 64-bit output word and 128-bit state. Its comparisons
against QCi QRNG at $n=121$ (Table~\ref{tab:prng_comparison}) are likewise non-significant and negligible (16-bit: $p=0.304$,
$d=+0.132$; 32-bit: $p=0.636$, $d=+0.061$). The null result for QCi SVD therefore holds under both PRNG baselines.

\textbf{Formal TOST equivalence testing did not establish positive
equivalence at current sample sizes.} The 90\% CI for Cohen's $d$
was not contained within the $\pm 0.20$ margin in any comparison (Table~\ref{tab:main}).
At $|d|\approx 0.08$ (QCi SVD 16-bit, $n=121$), the 90\% CI would fit within $\pm 0.20$ at about $n=380$ per condition if the estimate stayed the same, which gives about a 50\% chance of establishing equivalence; 80\% power would need about $n=860$.
This is a precision limitation, not a finding of non-equivalence: the
point estimates are negligible in 20 of 22 comparisons, and those
CIs are centered close to zero.

\textbf{Cross-source concordance.} Table~\ref{tab:main} contains ten
conditions run with both QRNG sources against the same MT19937 baseline:
SVD 16-bit, SVD 32-bit, K-Means 16-bit, K-Means 32-bit and RF 16-bit at
$n=80$, and SVD 16-bit,
SVD 32-bit, K-Means 16-bit, K-Means 32-bit and RF 16-bit at $n=121$. The
two sources agree in the sign of $d$ in six of the ten: RF 16-bit at
$n=80$ (QCi \mbox{$d=-0.075$}, ANU \mbox{$d=-0.029$}) and at $n=121$
($-0.155$, $-0.180$), SVD 16-bit at $n=80$ ($+0.004$, $+0.024$), SVD
16-bit ($+0.079$, $+0.006$) and SVD 32-bit
($+0.007$, $+0.044$) at $n=121$, and K-Means 16-bit at $n=80$ ($-0.102$,
$-0.047$). Three of the four disagreements are in K-Means: K-Means 32-bit at
$n=80$ ($+0.014$, $-0.059$), K-Means 16-bit at $n=121$ ($+0.028$,
$-0.012$) and K-Means 32-bit at $n=121$ ($-0.130$, $+0.254$). In the
first two, both estimates are negligible; the third includes the ANU
result disclosed above, the only comparison in which either source
differs nominally from the baseline. The fourth is SVD 32-bit at $n=80$
(QCi \mbox{$d=-0.031$}, ANU \mbox{$d=+0.311$}). For Random Forest the two
quantum sources agree in every matched condition, and for SVD in three of
the four; for K-Means, the direction
of these small differences is not consistent across sources.

\subsection{Power Analysis and the \texorpdfstring{$n=121$}{n=121} Replication}
\label{sec:power}

The five QCi conditions were replicated at $n=121$ to achieve about 80\%
power for the pilot-estimated effect size of $d=0.36$. Each $n=121$
condition reuses the $n=80$ PRNG baseline trials (seeds 43--122) and adds
41 trials (seeds 123--163); its QRNG sample is a separate draw rather than
an extension of the $n=80$ QRNG sample. Because the baseline is shared,
the $n=121$ conditions are not independent of the $n=80$ conditions, and
the comparison across $n$ is presented as descriptive evidence rather than
an independent replication.

Moving from $n=80$ to $n=121$, $d$ changed (computed from unrounded $d$) by $+0.074$ for SVD 16-bit
($+0.004$ to $+0.079$), by $+0.038$ for SVD 32-bit ($-0.031$ to
$+0.007$), by $+0.130$ for K-Means 16-bit ($-0.102$ to $+0.028$), by
$-0.143$ for K-Means 32-bit ($+0.014$ to $-0.130$) and by $-0.079$ for RF
16-bit ($-0.075$ to $-0.155$). Each change is smaller than its standard
error (bootstrap SEs of 0.15 to 0.17 from 5{,}000 resamples that keep the
shared baseline trials together; the changes are 0.23 to 0.85 SE). Three
of the estimates change sign; for estimates this close to zero that is
unremarkable, and it is not treated as evidence either way. The conclusion
rests instead on the size of the estimates and on the formal tests: for
these five conditions at $n=121$, every $|d|$ is at most 0.155 (RF 16-bit), within the negligible
range, and no comparison approaches significance (minimum $p=0.230$).

The 90\% CIs narrowed at the larger sample size; for SVD 16-bit the
interval moved from $(-0.257,+0.266)$ at $n=80$ to $(-0.134,+0.291)$ at
$n=121$. In all five $n=121$ conditions, however, the intervals still
cross the $\pm 0.20$ boundary, so formal TOST equivalence is not
established (Table~\ref{tab:main}).

% -----------------------------------------------------------------------
\subsection{Bayesian Analysis}
\label{sec:bayesian}

Frequentist $t$-tests and TOST provide $p$-values and confidence
intervals but cannot directly quantify the evidence in favor of the
null hypothesis: a non-significant result may reflect genuine absence
of an effect or simply insufficient power. To complement the
frequentist analysis, we apply the Jeffreys--Zellner--Siow (JZS)
Bayes factor~\citep{rouder2009}, which expresses the relative evidence
for the null hypothesis ($H_0$: no difference) versus the
alternative ($H_1$: a non-zero effect).

We compute $\text{BF}_{01} = 1/\text{BF}_{10}$, the Bayes factor
favoring the null, using a zero-centered Cauchy prior placed on the
standardized effect size under $H_1$. The default scale $r = 0.707$
($= \sqrt{2}/2$) is the ``medium'' prior of \citet{rouder2009}; values
$\text{BF}_{01} > 3$ indicate at least moderate positive evidence for
the null and $\text{BF}_{01} > 10$ indicate strong evidence on
Jeffreys' scale. Prior sensitivity is assessed at a narrow scale
($r = 0.5$) and a wide scale ($r = 1.0$); a result is marked
\emph{robust} when the Jeffreys evidence category is unchanged across
all three scales. Computations used \texttt{pingouin}~0.6.1 with the
Welch $t$-statistic; the Welch--Satterthwaite correction changes
$\text{BF}_{01}$ by less than 0.001 in all conditions; with equal group
sizes the Welch and pooled $t$ statistics coincide, and variance ratios
stay below $1.5\times$ throughout this study.

\begin{table}[t]
\caption{JZS Bayes factors ($\text{BF}_{01}$, Cauchy prior $r{=}0.707$)
for all 22 comparisons. $\text{BF}_{01}>1$ favors $H_0$; Jeffreys
categories: anecdotal ($1 < \text{BF}_{01} \leq 3$), moderate
($3 < \text{BF}_{01} \leq 10$). ``Robust'' indicates the Jeffreys
category is unchanged across prior scales $r \in \{0.5, 0.707, 1.0\}$.
$^\dagger$Default and wide priors: moderate; narrow prior ($r{=}0.5$):
anecdotal (boundary case, $\text{BF}_{01}$ near~3).
$^\ddagger$Default and wide priors: anecdotal for $H_0$; narrow prior:
anecdotal for $H_1$ ($\text{BF}_{01}=0.90$).
$^\S$Narrow and default priors: anecdotal for $H_0$; wide prior
($r{=}1.0$): moderate.
$^\P$Narrow and default priors: anecdotal for $H_1$ ($\text{BF}_{01}=0.80$ and $0.99$); wide prior ($r{=}1.0$): anecdotal for $H_0$ ($\text{BF}_{01}=1.28$).}
\label{tab:bayes}
\begin{center}
\small
\begin{tabular}{@{}lrrll@{}}
\toprule
Experiment & $n$ & $\text{BF}_{01}$ ($r{=}0.707$) & Jeffreys Category & Robust? \\
\midrule
\multicolumn{5}{l}{\textit{QCi QRNG vs.\ MT19937 ($n=80$)}} \\[2pt]
SVD 16-bit         & 80  & 5.86 & moderate for $H_0$ & Yes \\
SVD 32-bit         & 80  & 5.76 & moderate for $H_0$ & Yes \\
K-Means 16-bit     & 80  & 4.84 & moderate for $H_0$ & Yes \\
K-Means 32-bit     & 80  & 5.84 & moderate for $H_0$ & Yes \\
RF 16-bit          & 80  & 5.28 & moderate for $H_0$ & Yes \\
\midrule
\multicolumn{5}{l}{\textit{QCi QRNG vs.\ MT19937 ($n=121$)}} \\[2pt]
SVD 16-bit         & 121 & 5.96 & moderate for $H_0$ & Yes \\
SVD 32-bit         & 121 & 7.10 & moderate for $H_0$ & Yes \\
K-Means 16-bit     & 121 & 6.95 & moderate for $H_0$ & Yes \\
K-Means 32-bit     & 121 & 4.40 & moderate for $H_0$ & Yes \\
RF 16-bit          & 121 & 3.59 & moderate for $H_0$ & No$^\dagger$ \\
\midrule
\multicolumn{5}{l}{\textit{ANU QRNG vs.\ MT19937 ($n=80$)}} \\[2pt]
SVD 16-bit                      & 80  & 5.80 & moderate for $H_0$ & Yes \\
SVD 32-bit                      & 80  & 0.99 & anecdotal for $H_1$ & No$^\P$ \\
K-Means 16-bit                  & 80  & 5.62 & moderate for $H_0$ & Yes \\
K-Means 32-bit                  & 80  & 5.49 & moderate for $H_0$ & Yes \\
RF 16-bit                       & 80  & 5.77 & moderate for $H_0$ & Yes \\
\midrule
\multicolumn{5}{l}{\textit{ANU QRNG vs.\ MT19937 ($n=121$)}} \\[2pt]
SVD 16-bit       & 121 & 7.10 & moderate for $H_0$ & Yes \\
SVD 32-bit       & 121 & 6.72 & moderate for $H_0$ & Yes \\
K-Means 16-bit       & 121 & 7.08 & moderate for $H_0$  & Yes \\
K-Means 32-bit       & 121 & 1.14 & anecdotal for $H_0$ & No$^\ddagger$ \\
RF 16-bit            & 121 & 2.81 & anecdotal for $H_0$ & No$^\S$ \\
\midrule
\multicolumn{5}{l}{\textit{PRNG baseline: PCG64 vs.\ QCi ($n=121$)}} \\[2pt]
SVD 16-bit                   & 121 & 4.31 & moderate for $H_0$  & Yes \\
SVD 32-bit                   & 121 & 6.39 & moderate for $H_0$  & Yes \\
\bottomrule
\end{tabular}
\end{center}
\end{table}

Table~\ref{tab:bayes} reports $\text{BF}_{01}$ for all 22 comparisons.
Twenty-one of the 22 values exceed 1; the exception is ANU SVD 32-bit at
$n=80$ ($\text{BF}_{01} = 0.99$), indecisive evidence (nominally anecdotal for the alternative) at the default prior. Nineteen of the 22
comparisons yield $\text{BF}_{01} > 3$ (at least moderate evidence for
the null); the exceptions are ANU SVD 32-bit at $n=80$
($\text{BF}_{01} = 0.99$), ANU K-Means 32-bit at $n=121$
($\text{BF}_{01} = 1.14$) and ANU RF 16-bit at $n=121$
($\text{BF}_{01} = 2.81$), the last two anecdotal evidence for the null.

The prior robustness check shows that 18 of 22 results are fully
consistent across narrow, default, and wide scales. Four are not: RF
16-bit QCi $n{=}121$ ($\text{BF}_{01} = 3.59$) shifts from moderate to
anecdotal under the narrow prior ($r = 0.5$) only; ANU RF 16-bit
$n{=}121$ ($\text{BF}_{01} = 2.81$) is anecdotal under the narrow and
default priors and moderate under the wide prior; ANU K-Means 32-bit
$n{=}121$ ($\text{BF}_{01} = 1.14$) is anecdotal for the null under the
default and wide priors and anecdotal for the alternative under the
narrow prior ($\text{BF}_{01} = 0.90$); and ANU SVD 32-bit $n{=}80$
($\text{BF}_{01} = 0.99$) is anecdotal for the alternative under the
narrow and default priors ($\text{BF}_{01} = 0.80$ and $0.99$) and
anecdotal for the null under the wide prior ($\text{BF}_{01} = 1.28$). Two of these are boundary cases that move between moderate and
anecdotal evidence for the null depending on the prior (RF 16-bit QCi
$n{=}121$ and ANU RF 16-bit $n{=}121$); under every prior they still
favor the null. The other two, ANU K-Means 32-bit $n{=}121$ and ANU SVD
32-bit $n{=}80$, cross toward the alternative under at least one prior;
both are treated in Section~\ref{sec:findings}. Excluding those two
comparisons, all 20 remaining
comparisons favor the null under all three priors
($\text{BF}_{01} \geq 2.13$).

The Bayesian and frequentist results are largely concordant: 21 of 22 comparisons are non-significant by Welch's $t$-test, and 21 of 22 yield $\text{BF}_{01} > 1$ at the default prior, 19 of them above 3. The two frameworks single out different comparisons, however. Welch's test singles out ANU K-Means 32-bit at $n=121$ ($p=0.0497$), whose $\text{BF}_{01}=1.14$ does not favor the alternative, and the Bayes factor singles out ANU SVD 32-bit at $n=80$ ($\text{BF}_{01}=0.99$), whose $p=0.0507$ is not significant. Both are borderline in both frameworks. Apart from these two borderline comparisons, the agreement of the two frameworks, which are computed from the same $t$ statistics and are therefore not independent, is consistent with no meaningful difference between QRNG and PRNG sources for the algorithms and scales tested.

% -----------------------------------------------------------------------
\section{Discussion}
\label{sec:discussion}

\subsection{Theoretical Grounding for the Absence of a Detectable Effect}
\label{sec:theory}

We offer the following as a plausible mechanistic account rather than a
formally demonstrated result: the absence of a detectable difference may
have a mechanistic explanation rooted in the mathematical requirements of
the algorithms under test. MT19937 provides 623-dimensional equidistribution at 32-bit precision and fails only the linear-complexity tests of BigCrush; PCG64 passes the standard batteries. The projection matrix $\mathbf{\Omega}$ in
Equation~\eqref{eq:svd-proj} requires $5{,}000\times 50 = 250{,}000$
Gaussian values, but the \emph{intrinsic dimensionality} of the randomness requirement for
a rank-$k=50$ approximation is plausibly governed more by the target rank
than by the full matrix size, though this heuristic is not established as
a formal theorem in the present work. The probabilistic error bounds of~\citet{halko2011} are proved for Gaussian test matrices, which both PCG64 and MT19937 are used here to generate; we do not claim a formal guarantee for other distributions.

K-Means initialization needs only 10 centroid indices drawn from a 3{,}000-point dataset, a small task that any high-quality PRNG handles uniformly. Random Forest depends on many independent random draws that only need to be individually uniform; it does not depend on the joint structure of a large block of random numbers.

Under the conditions tested here, no robust difference was observed between
QRNG and high-quality PRNG sources, although a small difference for the ANU 32-bit source cannot be ruled out. Algorithms with genuinely higher-dimensional
or more subtle joint randomness requirements than those studied here may show
different results.

\subsection{Practical Implications}
\label{sec:practical}

\textbf{API-based QRNG introduces substantial computational overhead for the workloads tested here, without a corresponding measurable benefit in algorithm performance.} Times are mean wall times in seconds on consumer hardware with residential broadband (exact specifications are omitted for anonymity), unless marked as estimates. Generating one $5{,}000\times50$ Gaussian projection matrix locally takes about 2 to 3~ms: 0.00237~s with PCG64 (SD 0.00069) and 0.00303~s with MT19937 (SD 0.00048), each the mean of a 100-iteration benchmark. A QCi trial, which fetches $250{,}000$ \texttt{uint16} in 3 HTTP requests, is estimated at about 1~s, roughly 430 times the PCG64 time; this is an estimate, $3\times$ the measured probe latency of 0.34~s, not a measured total. A complete ANU SVD trial with the paid API (fetch, transform and both SVD computations) in the $n=121$ run took a measured 21.6~s (SD 0.7) at 32-bit with four requests in flight, about $9{,}000$ times the PCG64 time. That rate was not sustainable: the service began dropping connections at four concurrent requests, so the remaining $n=121$ trials ran at two concurrent requests with a deliberate 0.35~s pause per request, at a measured 124.9~s per trial (SD 2.3), of which about 86~s is the pause. On the free tier, the limit of one request per minute (62~s between requests in practice) made direct SVD infeasible: a 16-bit trial would need about 245 requests, an estimated 4.2~hours, which motivated the move to the paid tier. The engineering cost (API authentication, quota
management, network dependency, retry logic, and latency overhead) did
not yield a measurable performance benefit, suggesting that workload
selection matters when evaluating where API-based QRNG adoption adds
value. This conclusion applies specifically to API-based QRNG; local
QRNG hardware with direct memory access has a different latency profile
and would require separate evaluation.

These overheads are properties of API-based access, not evidence about the devices themselves. The ANU service measures quantum fluctuations of the vacuum, and the generator described in the publication it cites for technical details~\citep{symul2011} was reported to pass the NIST statistical test suite and the Diehard battery. QCi describes its uQRNG as a source of uniformly distributed quantum random numbers~\citep{qci_uqrng}. Our results concern what these three algorithms require of a random source, not the quality of QRNG hardware.

\textbf{Quantum advantage cannot be ruled out for algorithms with
fundamentally different randomness requirements.} The absence of a
detectable difference is specific to the three algorithms and scales tested. Algorithms requiring
high-dimensional, correlated random structure (for example, quantum-native
simulation algorithms, high-dimensional Monte Carlo near phase transitions~\citep{ghersi2017}, or algorithms operating at the statistical limits of
the generator's period) may exhibit genuine sensitivity to the randomness
source. The finding that standard PRNGs were sufficient in our experiments for randomized
SVD, K-Means, and Random Forest should not be generalized to this broader
class without direct empirical testing.

\textbf{Reproducibility remains an advantage of PRNG even in the
null-result regime.} Seeded PRNG experiments are fully reproducible;
QRNG-based experiments produce non-reproducible outputs by design,
complicating debugging, verification, and exact replication. In the
absence of a demonstrated performance benefit, this reproducibility cost is an additional practical consideration for QRNG adoption in ML research workflows.

\textbf{Outcome metrics are not directly commensurable across algorithms.}
Frobenius reconstruction error (SVD), inertia (K-Means), and
out-of-bag error rate (Random Forest) capture different aspects of
algorithmic behavior and are not directly comparable measures of
``stability.'' We do not claim a single unified notion of
randomness-source quality across algorithms; rather, we report that no
metric, in any of the three algorithms tested, showed a difference between
QRNG and PRNG sources that was robust across tests or supported by the
Bayes factors, although two borderline comparisons (ANU K-Means 32-bit at $n=121$ and ANU SVD 32-bit at $n=80$) are discussed in Section~\ref{sec:findings}.

\subsection{Limitations}
\label{sec:limitations}

\textbf{Synthetic datasets only.} All experiments used synthetic datasets
from \texttt{make\_blobs}. It is possible that structure present in real
datasets (spatial autocorrelation, imbalanced class frequencies, or
correlational geometry that interacts specifically with the pseudo-random
sequence) could produce measurable differences not observed here. Future
work should replicate these comparisons on real datasets from standard
benchmarks (e.g., UCI ML Repository).

\textbf{TOST equivalence not established for any comparison.} The formal
equivalence criterion (90\% CI within $\pm 0.20$ Cohen's $d$) was not
met for any comparison at current sample sizes. If the point estimates stayed the same, the 90\% CI would fit within the margin at about $n=380$ per condition for $|d|\approx 0.08$ (SVD) and about $n=570$ for K-Means 16-bit ($d=-0.102$), each with about a 50\% chance of establishing equivalence. We did not run at these sample sizes for two reasons.
First, this is a preliminary study, and the sample sizes
used here were chosen prospectively to detect the effect size a pilot
study suggested was plausible, not to establish formal equivalence.
Second, QRNG data collection is metered and rate-limited, which places
a practical ceiling on trial counts within the time and budget available
for this study. Neither constraint undermines what the study does
establish: the $n=121$ comparisons have about 80\% power for the pilot effect size ($d=0.36$) and the $n=80$ comparisons about 80\% power for $d\approx 0.45$, the observed effects
are negligible in 20 of 22 comparisons (the exceptions are $d=+0.254$, ANU
K-Means 32-bit at $n=121$, and $d=+0.311$, ANU SVD 32-bit at $n=80$), and the Bayesian
analysis quantifies the evidence for the null ($\text{BF}_{01}$ above 1 in 21 of 22 comparisons and above 3 in 19) rather than relying on failure to reject. We view scaling to
the sizes needed for 80\% power (about $n=860$ to $1{,}290$ per condition) for one or
more of these algorithms as a natural and valuable
direction for follow-on work, particularly given the small effect sizes
that motivate the equivalence question in the first place.

\textbf{Single algorithm scale.} All primary experiments used a fixed
dataset scale ($5{,}000\times 5{,}000$ for SVD; 3{,}000 samples for
K-Means and RF). An exploratory multi-scale SVD sweep at $n=20$ across
seven scales found no significant differences at any scale, but these
results were not adequately powered for inferential conclusions.

\textbf{Transform confound.} In the SVD experiments the QRNG and PRNG arms convert integers to Gaussian values by different routes, and we did not run a control that passes MT19937 integers through the QRNG transform, so a transform effect cannot be separated from a source effect there. K-Means has a difference of a similar kind: QRNG integers select starting centroids by a modulo mapping that can repeat an index, while the PRNG arm selects them through scikit-learn's seeded sampling without replacement, and no control isolates this. Random Forest uses the integer as the \texttt{random\_state} seed in both arms and is not affected.

% -----------------------------------------------------------------------
\section{Conclusion}
\label{sec:conclusion}

Across Randomized SVD, K-Means clustering, and Random Forest
classification (three randomized algorithms differing in their randomness
injection patterns, scales, and output metrics), 21 of 22 comparisons
showed no statistically significant difference between QRNG and PRNG
sources at the 0.05 level ($p \geq 0.0507$, $|d| \leq 0.311$). The one exception, ANU
K-Means 32-bit at $n=121$ ($p=0.0497$, $d=+0.254$), was not supported by
two alternative tests, a Bayes factor, or correction for multiple
comparisons (Section~\ref{sec:findings}). The overall pattern is consistent
across two PRNG algorithms (MT19937 throughout, PCG64 for QCi SVD at $n=121$), two independent QRNG sources
(QCi photonic cloud and ANU quantum random number service), and sample sizes
up to $n=121$ for all five primary conditions. No statistically significant difference was detected for Randomized
SVD or Random Forest in any comparison (the ANU SVD 32-bit comparison at $n=80$ was borderline, $p=0.0507$); for K-Means, one of eight
comparisons (ANU K-Means 32-bit at $n=121$) showed a nominally significant
difference that did not survive alternative tests or correction for
multiple comparisons (Section~\ref{sec:findings}).
Complementary Bayesian analysis provides moderate evidence for the
null in 19 of 22 comparisons, anecdotal evidence for the null in two, and
indecisive evidence (nominally anecdotal for the alternative) in one under the default prior (ANU
SVD 32-bit at $n=80$, $\text{BF}_{01}=0.99$); the $\text{BF}_{01}$ range is
0.99--7.10. The Bayes factors provide moderate evidence that no meaningful difference is detectable between QRNG and PRNG sources in 19 of the 22 comparisons, and only anecdotal or indecisive evidence in the other three, and the frequentist tests are non-significant in 21 of the 22, under the tested algorithms, scales, and datasets. This
is not a general claim about randomness-source equivalence; it is a
workload-specific finding.

For the algorithms and scales studied here, we detected no robust difference in performance between PRNG and QRNG sources; organizations evaluating QRNG adoption should
ground decisions in prospective empirical testing on their specific
workloads.

We note that these findings should be read algorithm-by-algorithm rather
than as a unified claim about randomness-source quality. Frobenius
reconstruction error (SVD), inertia (K-Means), and out-of-bag error rate
(Random Forest) measure different aspects of algorithmic behavior. The
consistent result is that no metric, in any of the three algorithms,
showed a difference between QRNG and PRNG sources that was robust across
tests or supported by the Bayes factors under the specific conditions
tested, although two borderline comparisons (ANU K-Means 32-bit at $n=121$ and ANU SVD 32-bit at $n=80$) are discussed in Section~\ref{sec:findings}.

Future work should prioritize: (1)~replication on real-world datasets with
complex distributional structure; (2)~testing quantum-native algorithms
where randomness dimensionality requirements exceed what modern PRNGs can
efficiently approximate; (3)~comparison against local QRNG hardware
with direct memory access, which eliminates the API latency confound and
allows a cleaner hardware-versus-software evaluation; and (4)~extending
Random Forest's randomness injection to the loop level, for instance by
drawing QRNG-derived bootstrap samples directly per tree rather than
passing a single integer seed, to more directly test loop-level
consumption of the randomness source.

\subsubsection*{Broader Impact Statement}
This work compares the empirical performance of randomness sources for
machine learning. We do not anticipate negative societal impact. A
potential misuse would be selective citation of our null results to
justify use of \emph{lower-quality} randomness sources; we caution that
our null results are specific to the high-quality PRNG algorithms (PCG64,
MT19937) tested here and should not be generalized to structurally
deficient generators. We further caution that this work should not be
read as a general statement about quantum randomness; the findings are
specific to the three algorithms, scales, and datasets tested here, and
should not be used to dismiss QRNG research in domains where randomness
quality may genuinely matter (e.g., cryptography, high-dimensional Monte
Carlo methods, or quantum-native algorithms). Additionally, QRNG-based
experiments are
inherently non-reproducible, which has implications for scientific
replicability norms in ML research, a consideration that extends beyond
the performance question studied here.

\subsubsection*{Use of AI Assistance}
We used an AI assistant (Claude, Anthropic) for coding assistance and for editing the manuscript text. The study design, data collection, interpretation and conclusions are the authors' own, and every number in the tables and statistical results was recomputed by script from the per-trial result files, and the ANU SVD $n=80$ errors from the archived raw values.

\appendix
\section{Sensitivity analyses for the ANU SVD 32-bit comparison at \texorpdfstring{$n=80$}{n=80}}
\label{app:anu_svd_n80}

The primary comparison in Table~\ref{tab:main} is borderline (Welch $p=0.0507$, $d=+0.311$, $\text{BF}_{01}=0.99$). We examined it with analyses that do not assume normality, with the independent $n=121$ ANU sample, and with the collection record. These analyses were run after the primary result was known. They are descriptive and do not replace it. Table~\ref{tab:anu_svd_sens} lists all of them, including those that point in different directions; with 27 tests run in total, the Bonferroni threshold is 0.00185, and only the normality test of the MT19937 baseline falls below it.

The rank-based test is less suggestive than the primary comparison (Mann--Whitney $p=0.187$), while a permutation test on the difference in means gives $p=0.051$. The MT19937 baseline errors are right-skewed (skewness $+0.80$, Shapiro--Wilk $p=0.0009$), and the difference in means ($+0.81$) is much larger than the difference in medians, which is small and in the opposite direction ($-0.107$), consistent with that skew. The independent $n=121$ ANU 32-bit sample is consistent with the $n=80$ sample (Welch $p=0.181$), and pooling all 201 ANU 32-bit trials against the 121 MT19937 baseline trials gives $p=0.287$, $d=+0.120$ and $\text{BF}_{01}$ of 3.38, 4.58 and 6.32 at the narrow, default and wide priors. The error was unrelated to the number of top-up requests or bursts in a trial ($|\rho|\leq 0.035$). ANU 32-bit error did rise with collection order (Spearman $\rho=+0.216$, $p=0.055$; mean error by collection batch 1440.72 for the first trial alone, then 1442.06, 1442.55 and 1443.53, Kruskal--Wallis $p=0.060$), a trend not seen at 16-bit; we have no explanation for it and report it without adjustment. We cannot rule out a small difference for the ANU 32-bit source.

\begin{table}[h]
\caption{All sensitivity analyses of the ANU SVD comparisons at $n=80$ against the MT19937 baseline (seeds 43--122), in the order of the sensitivity analysis record; the 27 tests listed after the primary Welch rows are all the tests run (Bonferroni threshold 0.00185). Shifts, differences and $d$ are PRNG minus ANU (positive: lower ANU error) unless stated. Bootstrap CIs use 10{,}000 resamples; the permutation test uses 100{,}000 permutations. Collection batches are the logged runs that completed each trial.}
\label{tab:anu_svd_sens}
\begin{center}
\small
\begin{tabular}{@{}p{6.2cm}p{2.7cm}p{6.6cm}@{}}
\toprule
Analysis & Statistic & Value \\
\midrule
\multicolumn{3}{@{}l}{\textit{ANU SVD 32-bit}} \\
Welch $t$ (primary) & $p$; $d$ & 0.0507; $+0.311$ \\
Mann--Whitney $U$ & $p$ & 0.187 \\
Permutation test, difference in means & $p$ (difference) & 0.051 ($+0.81$) \\
Hodges--Lehmann shift & estimate (95\% CI) & $+0.613$ ($-0.273$, $+1.407$) \\
Difference in medians & estimate (95\% CI) & $-0.107$ ($-0.743$, $+1.488$) \\
Shapiro--Wilk, MT19937 arm (both bit widths) & $p$ & 0.0009 \\
Shapiro--Wilk, ANU arm & $p$ & 0.285 \\
ANU $n=121$ vs.\ $n=80$ samples & Welch $p$; $d$ & 0.181; $+0.182$ ($n=121$ minus $n=80$) \\
Pooled ANU (201) vs.\ MT19937 (121) & $p$; $d$; $\text{BF}_{01}$ & 0.287; $+0.120$; 3.38, 4.58, 6.32 ($r=0.5$, 0.707, 1.0) \\
Trials with vs.\ without top-ups (57 vs.\ 23) & Welch $p$; MW $p$; $d$ & 0.461; 0.470; $+0.172$ (without minus with) \\
Error vs.\ top-up count & Spearman $\rho$ ($p$) & $-0.035$ (0.758) \\
Error vs.\ bursts, burst log & Spearman $\rho$ ($p$) & $-0.019$ (0.866) \\
Error vs.\ bursts, manifest proxy & Spearman $\rho$ ($p$) & $+0.003$ (0.982) \\
Error vs.\ trial index & Spearman $\rho$ ($p$) & $+0.216$ (0.055) \\
Trials 1--40 vs.\ 41--80 & means; Welch $p$ & 1442.44 vs.\ 1443.22; 0.147 \\
Error by collection batch (1, 16, 30, 33 trials) & means; Kruskal--Wallis $p$ & 1440.72, 1442.06, 1442.55, 1443.53; 0.060 \\
\midrule
\multicolumn{3}{@{}l}{\textit{ANU SVD 16-bit}} \\
Welch $t$ (primary) & $p$; $d$ & 0.878; $+0.024$ \\
Mann--Whitney $U$ & $p$ & 0.866 \\
Permutation test, difference in means & $p$ (difference) & 0.877 ($+0.07$) \\
Hodges--Lehmann shift & estimate (95\% CI) & $+0.084$ ($-0.829$, $+0.934$) \\
Difference in medians & estimate (95\% CI) & $-0.252$ ($-1.455$, $+1.409$) \\
Shapiro--Wilk, ANU arm & $p$ & 0.016 \\
ANU $n=121$ vs.\ $n=80$ samples & Welch $p$; $d$ & 0.836; $-0.030$ ($n=121$ minus $n=80$) \\
Pooled ANU (201) vs.\ MT19937 (121) & $p$; $d$; $\text{BF}_{01}$ & 0.957; $-0.006$; 5.70, 7.88, 11.02 ($r=0.5$, 0.707, 1.0) \\
Trials with vs.\ without top-ups (37 vs.\ 43) & Welch $p$; MW $p$; $d$ & 0.533; 0.556; $-0.140$ (without minus with) \\
Error vs.\ top-up count & Spearman $\rho$ ($p$) & $+0.057$ (0.619) \\
Error vs.\ bursts, burst log & Spearman $\rho$ ($p$) & $-0.081$ (0.476) \\
Error vs.\ bursts, manifest proxy & Spearman $\rho$ ($p$) & $-0.020$ (0.860) \\
Error vs.\ trial index & Spearman $\rho$ ($p$) & $-0.057$ (0.613) \\
Trials 1--40 vs.\ 41--80 & means; Welch $p$ & 1443.81 vs.\ 1443.33; 0.481 \\
Error by collection batch (8 batches) & Kruskal--Wallis $p$ & 0.455 \\
\bottomrule
\end{tabular}
\end{center}
\end{table}
\clearpage

\bibliography{references}
\bibliographystyle{tmlr}

\end{document}